%% file: main.tex
\documentclass[aps,prx,reprint,superscriptaddress,nofootinbib,longbibliography,floatfix]{revtex4-2}

\usepackage{graphicx}
\usepackage{amsmath,amssymb}
\usepackage{booktabs}
\newcommand{\ragged}{\raggedright\let\\\tabularnewline}
\usepackage{float}
\usepackage{xcolor}
\usepackage[colorlinks=true,linkcolor=blue!60!black,citecolor=blue!60!black,urlcolor=blue!60!black]{hyperref}
\usepackage[version=4]{mhchem}
\usepackage[acronym,nostyles]{glossaries}
\glsdisablehyper

\newcommand{\DeclareAcronym}[3]{%
  \newacronym{#2}{#2}{#3}%
  \newcommand{#1}{\gls{#2}}%
}
\DeclareAcronym{\ai}{AI}{artificial intelligence}
\DeclareAcronym{\api}{API}{application programming interface}
\DeclareAcronym{\cli}{CLI}{command-line interface}
\DeclareAcronym{\dfpt}{DFPT}{density-functional perturbation theory}
\DeclareAcronym{\dft}{DFT}{density-functional theory}
\DeclareAcronym{\hpc}{HPC}{high-performance computing}
\DeclareAcronym{\llm}{LLM}{large language model}
\DeclareAcronym{\mcdb}{MC3D}{Materials Cloud Three-Dimensional
Structure Database}
\DeclareAcronym{\mcp}{MCP}{Model Context Protocol}
\DeclareAcronym{\pbe}{PBE}{Perdew--Burke--Ernzerhof}
\newacronym{PBEsol}{PBEsol}{Perdew--Burke--Ernzerhof functional
revised for solids}
\DeclareAcronym{\qe}{QE}{Quantum ESPRESSO}
\DeclareAcronym{\scf}{SCF}{self-consistent field}
\DeclareAcronym{\ssh}{SSH}{Secure Shell}
\DeclareAcronym{\sssp}{SSSP}{Standard Solid-State Pseudopotentials}
\DeclareAcronym{\suppinfo}{SI}{Supplementary Information}
\newacronym{TO}{TO}{transverse optical}

\graphicspath{{figures/}}
\newcommand{\agentconfig}[2]{\textcolor[HTML]{#1}{\rule{0.7em}{0.7em}}%
\hspace{0.5em}#2}

\makeatletter
\def\maketitle{%
  \@author@finish
  \title@column\titleblock@produce
\suppressfloats[t]}
\makeatother

\newcommand{\papertitle}{Benchmarks, Skills and Workflows: Agentic AI for
Materials Simulations}
\hypersetup{
  pdftitle={Benchmarks, Skills and Workflows: Agentic AI for
  Materials Simulations},
  pdfauthor={Guoyuan Liu, Aleksandr Poliukhin, Junfeng Qiao, Nicola Marzari}
}

\begin{document}

\title{\papertitle}
\author{Guoyuan Liu}
\thanks{These authors contributed equally to this work.}
\affiliation{Theory and Simulation of Materials (THEOS), and National
  Centre for Computational Design and Discovery of Novel Materials
(MARVEL), École Polytechnique Fédérale de Lausanne, 1015 Lausanne, Switzerland}
\author{Aleksandr Poliukhin}
\thanks{These authors contributed equally to this work.}
\affiliation{Theory and Simulation of Materials (THEOS), and National
  Centre for Computational Design and Discovery of Novel Materials
(MARVEL), École Polytechnique Fédérale de Lausanne, 1015 Lausanne, Switzerland}
\author{Junfeng Qiao}
\thanks{These authors contributed equally to this work.}
\affiliation{PSI Center for Scientific Computing, Theory and Data,
Paul Scherrer Institute, 5232 Villigen PSI, Switzerland}
\author{Nicola Marzari}
\email{nm901@cam.ac.uk}
\affiliation{Theory of Condensed Matter, Cavendish Laboratory,
University of Cambridge, Cambridge CB3 0US, United Kingdom}

\date{\today}

\begin{abstract}
  \Gls{AI} agents can now autonomously perform tasks of
  varying complexity, from advanced software engineering
  tasks to frontier
  mathematical problems. We assess the capabilities needed in computational
  condensed-matter physics and materials science, with the goal of predicting
  material properties from first principles and ultimately launching
  autonomous materials discovery campaigns. We underscore the need for
  dedicated benchmarks that test agents' limits in both routine and
  advanced simulations and introduce one that
  measures how accurately and efficiently agents calculate electronic
  band structures and phonon frequencies. To help agents choose simulation
  parameters and coordinate multiple steps without additional reinforcement
  learning, we provide domain-specific skills and executable recipes from
  a conventional workflow engine. We find that agents can
  already estimate many properties with high accuracy, whereas the efficiency
  of these calculations still requires improvement for application in
  frontier materials simulations.
\end{abstract}

\maketitle
\glsresetall

\section{Introduction}
\label{sec:intro}

\begin{figure*}[t]
  \centering
  \includegraphics[width=0.95\textwidth]{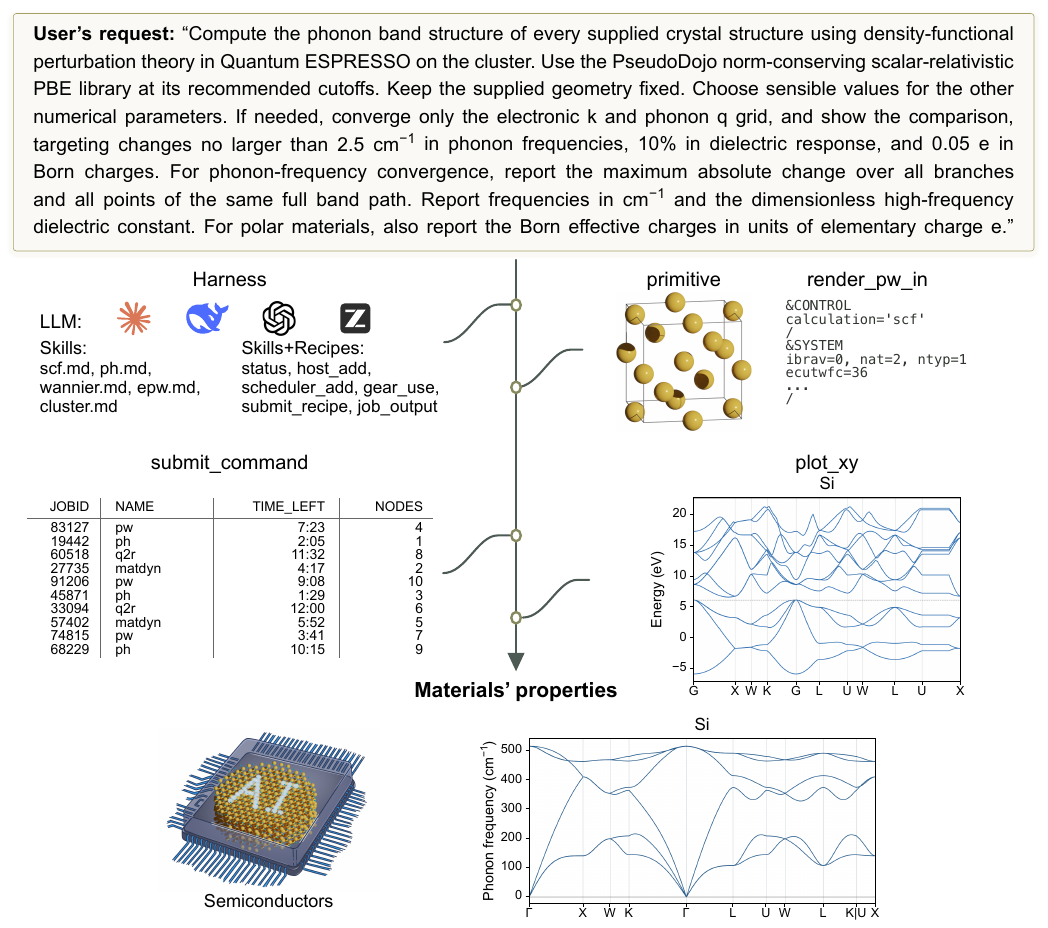}
  \caption{Illustrative example of a first-principles calculation of phonon
    frequencies using \glsentryshort{AI} agents.
    The \emph{Bare} harness connects a large language model to general-purpose
    tools. \emph{Skills} adds domain-specific instructions, and
    \emph{Skills+Recipes} adds executable workflows. In this example, the tools
    identify the primitive cell (\texttt{primitive}), prepare Quantum
    ESPRESSO input (\texttt{render\_pw\_in}), submit cluster jobs
    (\texttt{submit\_command}), and plot bands (\texttt{plot\_xy}).
    The plots show two examples of calculations for silicon.
    Claude Sonnet 5 (\emph{Bare}) calculated the electronic bands
    (center right), and GPT-6.2 Astra (\emph{Skills}) calculated the
    phonon dispersion (bottom right). Section~\ref{si:task_spec} of
    the \suppinfo{} gives further details, including the task-specific
  portion of the phonon prompt and the full evaluation rubric.}
  \label{fig:agent-workflow}
\end{figure*}

Agentic \ai{} reached the natural sciences through
\glspl{LLM} that can call domain
tools~\cite{boiko2023,mbran2024}. In computational condensed-matter physics
and materials science, this approach has grown rapidly. For example,
dedicated agent
frameworks can now plan, run, and postprocess \dft{}
calculations~\cite{autodft2026,dreams2025,elagente_solido2026,tritondft2026,matcomp2025,catmaster2026,xdft2026,lara2026,masgent2026,matclaw2026}.
However, these agents occasionally lose track of information
in long contexts~\cite{liu2024lost}, and even the largest models can
confidently produce wrong answers, especially when relevant information is
missing from their context~\cite{zhou2024reliable,ji2023hallucination}.

Evaluations are a primary way to advance \ai{} capabilities in specialized
domains. In condensed-matter physics and materials science,
benchmarks now assess several
aspects of agents' capabilities. These include static
questions about materials science and quantum
materials~\cite{mascqa2024,msqa2025,qmbench2025}, the correctness of
\api{} usage for simulation packages~\cite{mattools2025},
and the reproduction of published findings by coding agents~\cite{automat2026}.
Other benchmarks test agents on analytical and computational problems in
condensed matter theory~\cite{cmtbenchmark2026} and measure progress on open
physics problems
through proofs, certified computation, and
optimization~\cite{openphysicsbench2026}. End-to-end evaluations cover
research across theoretical, computational, and experimental
physics~\cite{frontierphysics2026}.
For materials simulations, benchmarks are beginning to test agents on
simple \dft{} tasks, assessing numerical accuracy, \hpc{}
parallelization, and accuracy--cost trade-offs~\cite{tritondft2026}.
Other evaluations cover individual research steps and workflows in which
agents run the simulations
themselves~\cite{compmatbench2026}. These efforts motivate further
evaluation of how domain instructions and workflow engines affect the
accuracy and computational cost of first-principles property calculations.

Calculating different properties of materials requires models and workflows
of varying complexity. Multi-stage calculations of properties
such as transport, band
renormalization~\cite{ponce_verification_2025}, or superconducting critical
temperatures~\cite{margine_giustino_2013} remain demanding. These workflows
typically consist of structure relaxation, phonon calculations,
and fine-grid property evaluation, and their cost and
fragility still demand extensive manual work. Moreover, quantitative
accuracy can require beyond-\dft{} levels of theory, such as
$GW$~\cite{Hedin_1965,hybertsen_gw_1986} or Koopmans
functionals~\cite{dabo_koopmans_2010,nguyen_koopmans-compliant_2018} for solids.
To manage this complexity, classical workflow engines such as
AiiDA~\cite{pizzi2016aiida,huber2020},
atomate~\cite{mathew2017atomate},
and pyiron~\cite{janssen2019pyiron} provide validated pipelines
with full provenance and remain the backbone of high-throughput studies.
Agents can build on these systems to construct workflows from
natural-language requests and
complement predefined recovery handlers
by diagnosing failures and adapting the calculation strategy.

To assess modern agents across this range of complexity, we develop a
benchmark in which agents receive a task in
natural language, perform the full calculation on \hpc{} resources, and report
results that are graded with curated references and rubrics.
Figure~\ref{fig:agent-workflow} illustrates one such task. The user supplies
crystal structures and asks the agent to calculate their phonon
dispersions. The agent chooses the simulation parameters,
prepares the input files, and submits the calculations to the cluster.
To check convergence for silicon, the agent repeated the calculations
with finer sampling and verified that the phonon frequencies changed
by less than the tolerance specified by the user. Our benchmark centers
on runs of this kind, in which the agent works without human intervention
from the initial request to the final report.

As a step beyond bare models, we introduce domain-specific skills and
reusable workflow recipes, building on approaches that augment agents with
tools and task
instructions~\cite{chemgraph2025,vaspilot2025,atomisticskills2026}.
We refer to these skills and recipes collectively as domain support.
To assess its effect on performance, we compare three augmentation
levels: \emph{Bare}, the unaugmented agent;
\emph{Skills}, which provides task instructions and accumulated experience
through the LICIA package; and \emph{Skills+Recipes}, which instead adds recipes
executed by a conventional workflow engine through ANTIA.
Sections~\ref{si:licia} and~\ref{si:antia} of the \suppinfo{} describe
LICIA and ANTIA, respectively.
Comparing these configurations identifies where instructions and workflow
management improve accuracy, reliability, and resource use, and where further
improvements in agentic \ai{} are needed.
Section~\ref{sec:verification} describes the benchmark design in detail,
and Sec.~\ref{sec:results} compares how agents at the three augmentation
levels perform on electronic band-structure and phonon calculations.
We analyze common errors and examine how agents use the available skills
and recipes. Finally, in Sec.~\ref{sec:discussion}, we assess the consistency of
the \llm{} Critic's judgments and discuss how repeated benchmarking can guide
the development of domain support.

\section{Benchmark Design}
\label{sec:verification}

\begin{figure*}[tp]
  \centering
  \includegraphics[width=\textwidth]{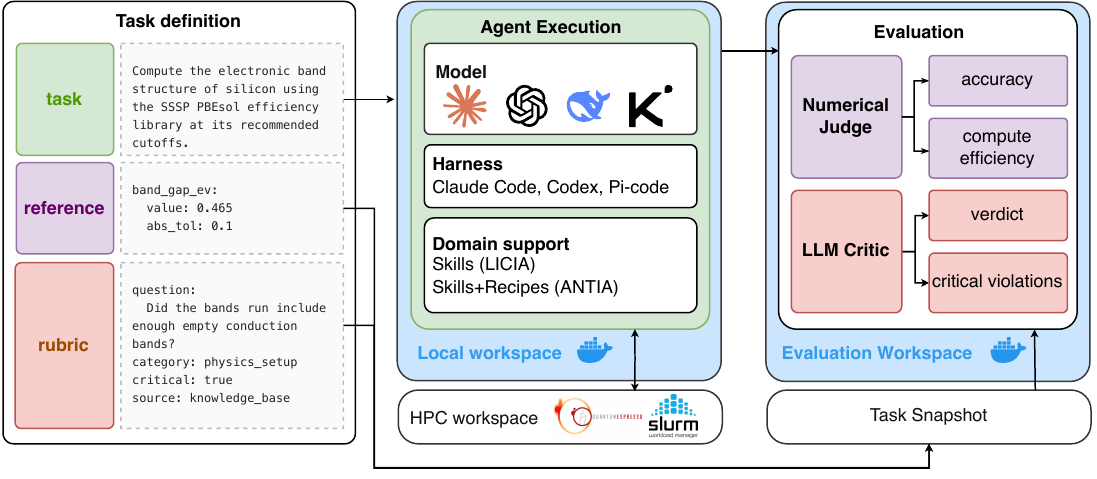}
  \caption{Benchmark design, illustrated for a band-structure calculation
    on silicon. The reference value, tolerance, and rubric item shown
    here are illustrative. The benchmark saves the complete task
    definition and gives
    the agent the prompt, withholding the reference values and rubric.
    The agent then works in a local container and submits jobs to the
    \glsentryshort{HPC} cluster. After execution, the numerical Judge
    compares the
    outputs with the references and measures compute efficiency.
    Finally, the \glsentryshort{LLM} Critic evaluates the workflow
  against the rubric and flags critical violations.}
  \label{fig:benchmark-workflow}
\end{figure*}

An important design decision follows from a simple observation. A calculated
band gap can agree with its reference value even if the agent used the
wrong crystal structure. We therefore evaluate both the numerical results
and the procedure that produced them. As shown in
Fig.~\ref{fig:benchmark-workflow}, the execution agent performs the
calculations, the numerical Judge checks the results, and the \llm{}
Critic assesses the procedure.

\subsection{Task}
Each task is a routine materials simulation that a domain expert can
complete in a few days. The ability to perform these simulations accurately
is fundamental to more advanced problems such as high-throughput
materials screening. To define a task, the author provides the execution agent
with a natural-language prompt, crystal structures,
a wall-clock budget, cluster access instructions, and a template for a
machine-readable report. For each material, the agent lists the output
files from its calculations and reports the requested physical quantities.
The agent's final message summarizes the results for the user. We retain
the report, the message, the execution trace, and the calculation files
for evaluation.

\subsection{Evaluation}
The numerical Judge is a deterministic program that measures numerical
accuracy and compute efficiency.
It extracts each requested quantity from the output files listed in the report
and compares it with a reference value. We use reference values from
\mbox{AiiDA}
workflows~\cite{pizzi2016aiida,huber2020} for the band-structure task.
The phonon workflow is adapted from the study of
carrier mobilities in semiconductors by Ponc\'e \emph{et al.}~\cite{Ponce_2021}.
We recomputed the reference values on dense $\mathbf{k}$- and
$\mathbf{q}$-point grids.
The \emph{numerical accuracy} $A$ is then the fraction of reference
material--quantity pairs
whose calculated values fall within the specified tolerances.
Examples of quantities used in this metric include the band gap of a
semiconductor and the frequency of an individual phonon branch at a
specified wave vector. Missing values count as failures.
The \emph{compute efficiency} $E$ measures the fraction of allocated CPU time
accounted for by the declared calculations. We estimate the CPU time
used by these calculations from the output files and obtain the total
allocation from the \hpc{} scheduler, in this case Slurm.
Trial calculations and failed attempts
can lower the efficiency below unity.
The \llm{} Critic assesses adherence to the task authors' rubric by examining
the execution trace, report, final message, and calculation files.
The Critic answers material-level questions once per material and
task-level questions once for the entire task. In general, each item is
a self-contained yes/no question about an aspect of the run that is
difficult to assess programmatically, such as the physical setup,
the workflow, or a possible hallucination by the agent
(see \suppinfo{}, Sec.~\ref{si:task_spec}, for both prompts and rubrics).
We adopt the binary question
format~\cite{qin2024infobench,cho2026bineval,
starace2025paperbench,arora2025healthbench}
and give the Critic one question at a time to reduce score variance
across evaluator models and improve agreement with human
reviewers~\cite{cook2024tick,lee2025checkeval,pan2026rubriceval}.
The Critic supports each answer with evidence, which the benchmark verifies.
We also label an item as critical if failing it invalidates the result
for the corresponding material or the entire task.
The \emph{verdict} $V$ is the weighted fraction of rubric items
passed, as defined in Eq.~\eqref{eq:critic-score} of the \suppinfo{}.

To combine the different aspects of the evaluation, we define the
\emph{overall score} $S$ as
\begin{equation}
  S = \text{pass rate} \times \frac{A + E + V}{3},
  \label{eq:overall-score}
\end{equation}
where the \emph{pass rate} is the fraction of material calculations with
no critical violations. If there are any task-level critical violations,
the pass rate is set to zero for the entire task. For the leaderboard,
we compute $A$ and $V$ over materials that pass the critical checks and
$E$ over the entire run.
We checked how consistently different Critic models identified critical
violations. Human reviewers also examined every task-level violation
flagged by the Critic.

To isolate their local workspaces, we run the agent and the Critic in
separate Docker containers. Each agent starts in a fresh local
workspace and submits jobs through Slurm over \ssh{}. On the \hpc{} cluster,
each run has its own directory in the user's scratch
space~\cite{cscs_filesystems}.
Runs under the same user account share file permissions, so these
directories provide no access control between runs. The Critic has
read-only access to the run artifacts and receives the rubric. We
withhold the reference values and the Judge's numerical accuracy score from the
Critic and give it no cluster credentials.
Section~\ref{si:benchmark} of the \suppinfo{} provides further details
on the benchmark architecture.

\section{Results}
\label{sec:results}
\subsection{Leaderboard}
\label{sec:leaderboard}

\begin{figure*}[t]
  \centering
  \includegraphics[width=\textwidth,trim=0 23bp 0 0,clip]{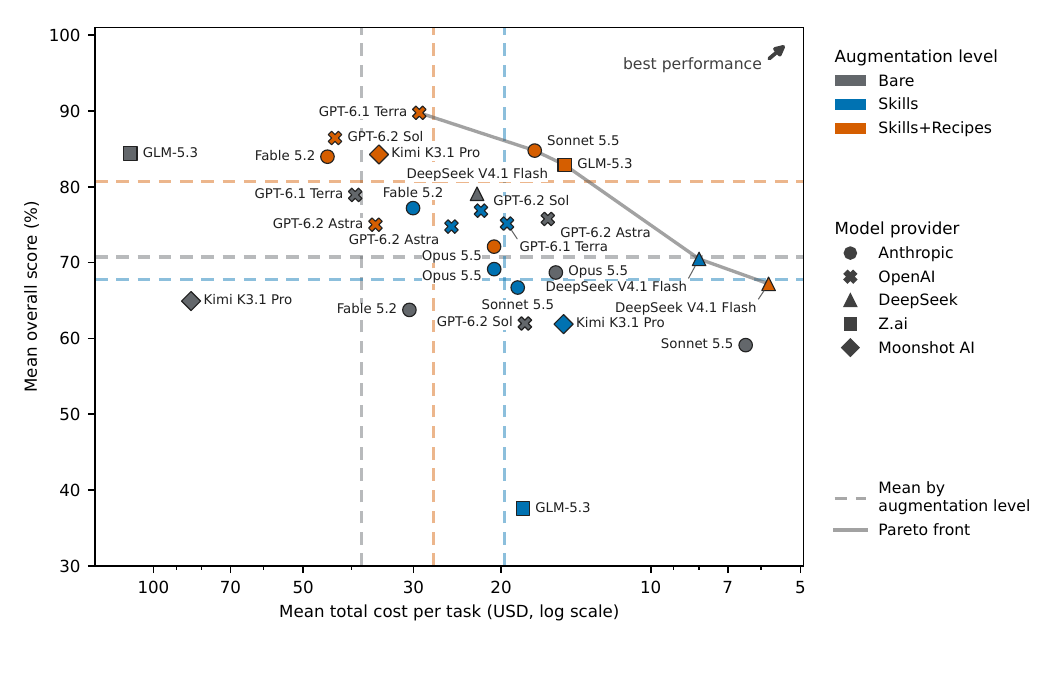}
  \caption{Mean overall score versus mean total cost per task for each
    agent configuration. Both axes give equal weight to the electronic
    band and phonon tasks. Cost decreases from left to right on a
    logarithmic scale and
    includes model inference at the \glsentryshort{API} rates in
    Table~\ref{tab:agent-spec}
    and allocated \glsentryshort{HPC} node-hours at the academic
    rate~\cite{cscs_academic_tariff_2026}. We compute scores using
    Eq.~\eqref{eq:overall-score}. Color denotes the
    augmentation level, and marker shape
    denotes the model provider. For each augmentation level, the horizontal
    and vertical dashed lines indicate the mean score and cost,
    respectively. The solid line connects the configurations on the
  observed Pareto frontier.}
  \label{fig:score-cost}
\end{figure*}

We start our analysis with the question of whether general-purpose coding
agents can reliably perform
materials simulations without additional domain knowledge. When agents
need guidance, we also ask whether written instructions suffice or
whether executable workflow recipes further improve their results.
To answer these questions, we compare nine models at three augmentation
levels (\emph{Bare},
\emph{Skills}, and \emph{Skills+Recipes}), for a total of 27 agent
configurations. We pair Claude with Claude Code and GPT with Codex to
test each model family in its native harness. For the three open-weight
models, we use \texttt{pi-coding-agent} because it provides a common
interface through OpenRouter.
We evaluate all 27 configurations on two tasks using
\qe{}, a software suite for first-principles materials
simulations~\cite{giannozzi2009qe,giannozzi2017qe}.
With this setup, the first task is to calculate electronic band structures
for 200 crystals
from the \mcdb{}~\cite{huber_mc3d_2026,prandini2018sssp}.
The second uses a four-step \dfpt{} workflow to calculate phonon
dispersions for ten cubic
semiconductors and insulators~\cite{Ponce_2021,vansetten2018pseudodojo}.
Section~\ref{si:task_spec} of the \suppinfo{} gives the initial prompt
and the full evaluation rubric for each task.

Figure~\ref{fig:score-cost} presents the main results of the benchmark
by comparing the overall score and total cost of each configuration.
Table~\ref{tab:agent-leaderboard} in the \suppinfo{} breaks down both
quantities into their components. We give the two tasks equal weight.
Among the \emph{Bare} agents, GLM-5.3 achieved the highest score at
the highest cost, whereas Sonnet 5.5 had both the lowest score and
the lowest cost. For such tasks, the cost of the simulations can far
exceed the cost of model inference. For example, GLM-5.3 in the
\emph{Bare} configuration cost \$108.73 per task for \hpc{} resources
and \$2.60 for inference, making it the most expensive configuration
in our study.

Across the nine models, adding skills increased mean numerical accuracy
from 95.2\,\% to 99.2\,\% and nearly halved the mean cost per task, from
\$38.17 to \$19.65. The mean cost of \hpc{} resources fell from \$33.71
to \$12.54 per task, while inference costs rose from \$4.46 to \$7.11.
Despite the gain in accuracy, the mean overall score fell from 70.7\,\% to
67.7\,\%, largely because of a critical violation by GLM-5.3.
On the band-structure task, GLM-5.3 with \emph{Skills} achieved
99.0\,\% numerical accuracy but received a score of zero. In this case,
the agent recorded an unsupported Fermi energy for \ce{OsTi} in an
intermediate progress report. Both the calculation output and the final
report gave the correct value. Because subsequent decisions can depend on
intermediate reports, the rubric treats a fabricated result in any report
as a critical violation for the entire task.
This case illustrates how a probabilistic agent can make an isolated
reporting error even when the calculation output contains the correct value.

With recipes, on the other hand, the largest gain was in compute efficiency.
Eight of the nine models achieved higher estimated compute efficiency
with \emph{Skills+Recipes} than with \emph{Skills} alone, and mean
compute efficiency rose from 35.7\,\% to 59.0\,\%. Four of the five
configurations on the observed Pareto frontier paired lower-tier models
with \emph{Skills+Recipes}, and the fifth was DeepSeek V4.1 Flash with
\emph{Skills}. In the first four cases, recipes may help lower-tier
models compete by specifying how
to set up and sequence calculations. The agent can then select a workflow
and adapt its parameters to the material. We can now use the results of the 54
runs to examine common errors made by \emph{Bare} agents and how
\emph{Skills} and \emph{Skills+Recipes} can help agents avoid them.

\subsection{Error patterns}

\begin{figure*}[tp]
  \centering
  \includegraphics[width=\textwidth]{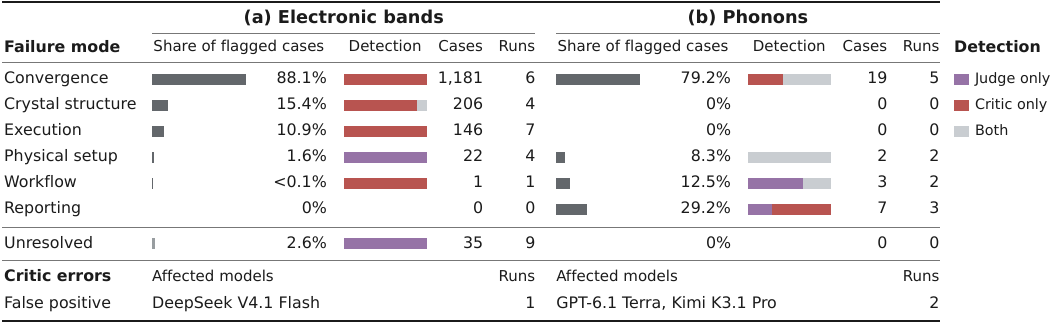}
  \caption{Failure modes across the nine \emph{Bare} agents, where each
    case represents one material in one run. The Judge or Critic flagged
    (a) 1,341 of 1,800 electronic band cases and (b) 24 of 90 phonon cases.
    Percentages refer to flagged cases within each task and can overlap
    across categories. Detection bars identify the checks that flagged
    each category. Human reviewers checked every task-level critical
    failure flagged by the Critic. The bottom row lists the runs with
  false positives, counted separately from material-level errors.}
  \label{fig:failure-modes}
\end{figure*}

\begin{figure*}[tp]
  \centering
  \includegraphics[width=\textwidth]{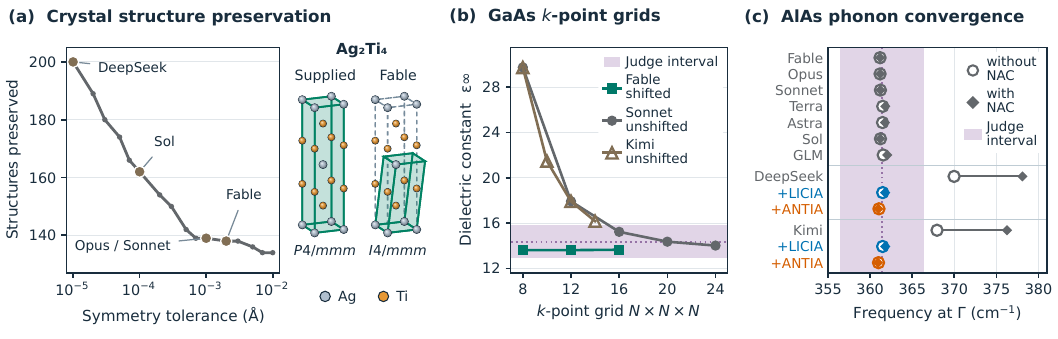}
  \caption{Examples of structure and convergence errors reconstructed
    from archived runs and their evaluations. All agents used the \emph{Bare}
    configuration unless marked +LICIA (\emph{Skills}) or
    +ANTIA (\emph{Skills+Recipes}).
    (a) In the electronic bands task, agents use crystal symmetry to
    select a path through high-symmetry $\mathbf{k}$ points. The gray
    curve shows
    how many of the 200 crystals retain their original space group and
    primitive-cell atom count as the symmetry tolerance increases.
    Brown points mark the tolerances used by individual agents.
    Terra, Astra, Kimi, and GLM used the supplied cells directly.
    For \ce{Ag2Ti4}, Fable's tolerance of $0.002$~\AA{} erased a small
    displacement of the Ti atoms and introduced spurious body centering.
    (b) In the phonon task, the unshifted $8^3$ $\mathbf{k}$-point grids used by
    Sonnet and Kimi gave dielectric constants for \ce{GaAs} more than twice
    the reference value. Sonnet's unshifted $16^3$ grid and Fable's
    shifted $8^3$ grid both met the tolerance.
    (c) The phonon task also tests the splitting of longitudinal optical
    (LO) and transverse optical (TO) modes at $\Gamma$ in \ce{AlAs}.
    Circles show the frequency of the unsplit optical triplet. Diamonds
    show the frequency of the TO pair after the nonanalytic correction
    (NAC) to the dynamical matrix~\cite{gonze1997dynamical}.
    In (b) and (c), dotted lines mark reference values and shaded bands
    show the Judge's tolerances. Cutoffs, solver thresholds, and
  parallelization settings also varied across runs.}
  \label{fig:failure-examples}
\end{figure*}

Figure~\ref{fig:failure-modes} summarizes the recurring error patterns
that the Judge and the Critic identified in the \emph{Bare} runs.
A~calculation can be flagged for methodological \mbox{shortcomings} even when
all numerical results fall within the specified tolerances.
Convergence was the most
frequent issue in both tasks. In the band-structure task, the Critic
flagged coarse $\mathbf{k}$-point meshes in 1,181 cases across six runs.
In the phonon task, 11 of the 19 cases with convergence issues had
both a numerical discrepancy and a negative Critic assessment in
this category. Interpreting these discrepancies requires examining
the physical assumptions behind the agents' choices.
One such choice concerns the treatment of crystal symmetry.
As Fig.~\ref{fig:failure-examples}(a) illustrates, an overly permissive
symmetry tolerance can change the structure before the calculation
begins. When selecting a $\mathbf{k}$-point path for \ce{Ag2Ti4}, Fable treated
small displacements of the Ti atoms as numerical noise. The resulting
body-centering symmetry reduced the primitive cell from six atoms to
three. Although the Fermi energy still fell within tolerance, the Critic
flagged the change in structure as a critical violation.

Another problem arises from insufficient $\mathbf{k}$-point sampling. In
\ce{GaAs}, the small direct gap at $\Gamma$ makes the calculated
dielectric response sensitive to the weight assigned to that point.
As Fig.~\ref{fig:failure-examples}(b) shows, Kimi and Sonnet submitted
results from $\Gamma$-centered $8^3$ meshes that overestimated the
high-frequency dielectric constant by more than a factor of two.
We classified Kimi's sampling choice as both a physical setup error and
a convergence error. Fable met the tolerance with a shifted $8^3$ mesh.
The shift provides an efficient way to avoid sampling the small gap
directly at $\Gamma$ without increasing the grid size. We found no
explicit indication that Fable chose the shift for this reason.
Sonnet also met the tolerance with a denser $16^3$ mesh but submitted
the result from the coarser mesh.

Phonon frequencies also depend on how tightly the agent converges
the \dfpt{} equations. Figure~\ref{fig:failure-examples}(c) illustrates
this problem for the \gls{TO} frequency at $\Gamma$ in \ce{AlAs}.
Among the \emph{Bare} agents, only DeepSeek and Kimi overestimated this
frequency beyond the Judge's tolerance. Both used a self-consistency
threshold of $10^{-12}$, the \qe{} default, whereas the other seven
chose tighter thresholds. With either \emph{Skills} or
\emph{Skills+Recipes}, DeepSeek and Kimi tightened the threshold to
$10^{-14}$ and passed all 33 numerical checks for \ce{AlAs}. The phonon
skill recommends thresholds between $10^{-14}$ and $10^{-16}$. Both
agents explicitly set the threshold even when the recipe provided a
default of $10^{-16}$. These examples illustrate how domain support can
help agents choose numerical parameters and motivate a closer look at
how it changes their behavior.

\subsection{Agent augmentation}
\label{sec:skills-recipes}

\begin{figure*}[t]
  \centering
  \includegraphics[width=\textwidth]{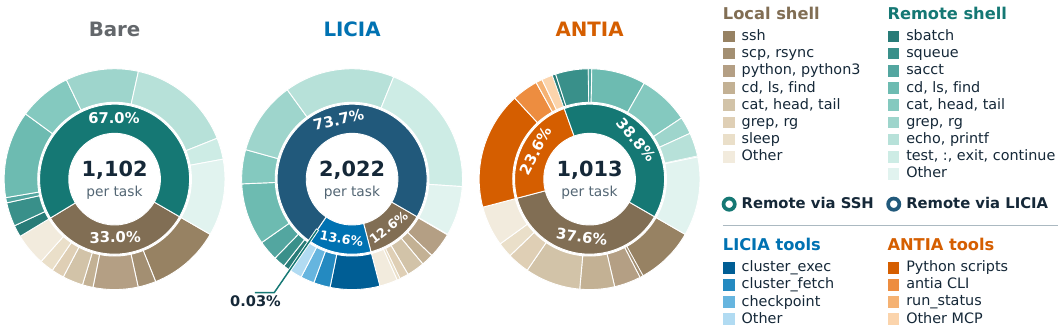}
  \caption{Shell commands and explicit calls to domain tools in the
    execution traces for \emph{Bare}, \emph{Skills} (LICIA), and
    \emph{Skills+Recipes} (ANTIA). Centers give mean counts per task,
    rounded down
    to whole numbers, with equal weight for the nine models and the two
    tasks. Inner rings show each category's share of the unrounded total.
    Shades in the outer rings distinguish commands and tools within
    each category.
    Remote commands sent via \texttt{ssh} or LICIA's
    \texttt{cluster\_exec} count separately from their local launchers.
    We group ANTIA calls made through Python, the command-line interface
    (CLI), and the Model Context Protocol (MCP), and omit operations
    internal to scripts and workflows. We count each command in a tool
  call once, regardless of how many times it executes.}
  \label{fig:tool-usage}
\end{figure*}

Interpreting agent behavior from execution traces is a challenging
and active area of research~\cite{gao2026interpret,wang2026trajectory}.
Many proprietary models provide only limited access to their
reasoning~\cite{openai_reasoning,anthropic_thinking}. We therefore
examine how agents use tools, which we can observe directly in the
traces. Across the 54 leaderboard runs, agents averaged 164.7 tool
calls per task with
\emph{Bare}, 372.5 with \emph{Skills}, and 233.0 with
\emph{Skills+Recipes}. We count each call when it starts, regardless
of whether it succeeds, and count each retry separately. Because
harnesses group commands into calls differently,
Fig.~\ref{fig:tool-usage} breaks down the individual commands within
each call. An \texttt{ssh} call that sends two commands
counts as one local and two remote commands.

In the \emph{Bare} configuration, agents sent 67.0\,\% of their shell
commands to the \hpc{} cluster via \ssh{}. These remote commands run
outside the local Docker container with the permissions of the cluster
account. Some \hpc{} facilities now provide isolated environments for
coding agents~\cite{llnl_blackhole,chimera_sandbox,cscs_coding_agents}.
Extending these restrictions to jobs that agents submit remains an open
problem~\cite{slurmtainer}.
In the \emph{Skills} configuration, LICIA directs agents to run
remote commands through \texttt{cluster\_exec} and retrieve files
through \texttt{cluster\_fetch}. Agents used \texttt{cluster\_exec}
in all 18 runs. They sent 26,848 of 26,860 remote commands through
this tool and the remaining 12 directly through \texttt{ssh}.
Both tools support optional logging. The execution tool also sets
a timeout on the local \ssh{} process.
With \emph{Skills+Recipes}, agents accessed ANTIA through
Python, the \cli{}, and the \mcp{}. Python was the most common route,
with 3,141 of 3,853 local Python invocations (81.5\,\%) attributable
to ANTIA. Agents wrote fewer remote commands than with \emph{Bare}
in 13 of 18 matched model--task pairs.

Overall, skills and workflow engines change how agents distribute
their work across tools while leaving them free to choose which tools
to use. For example, agents could still issue commands directly via
\ssh{} even when a dedicated tool was available. A useful next step
would be to compare this approach with a more restrictive setup in
which agents can call only the tools provided for a specific domain.

\section{Discussion}
\label{sec:discussion}

\begin{figure}[!t]
  \centering
  \includegraphics[width=\columnwidth]{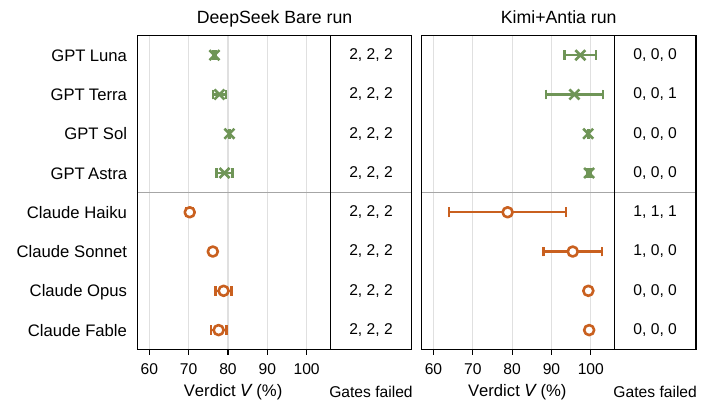}
  \caption{Dependence of the verdict on Critic model capability.
    Each Critic graded the same two band-structure runs three times.
    DeepSeek used \emph{Bare}, and Kimi used
    \emph{Skills+Recipes} (ANTIA). Markers show the mean verdict $V$, and error
    bars show one sample standard deviation. The numbers on the right
    of each panel count distinct failed critical questions in each
    repeat. They do not count rejected materials. Model tiers have no
  common quantitative scale across families.}
  \label{fig:capability}
\end{figure}

To examine how the choice of Critic affects the verdict $V$, we asked
each GPT and Claude Critic to grade two completed runs three times each.
DeepSeek ran in the \emph{Bare} configuration and Kimi ran with
\emph{Skills+Recipes}.
Figure~\ref{fig:capability} shows that the more capable Critics
generally agree on the verdicts and on which critical questions fail.
The mean verdicts of the four GPT Critics lie between 76.6\,\% and
80.4\,\% for the DeepSeek run and between 95.8\,\% and 99.6\,\% for the
Kimi run, so the choice among these Critics shifts $V$ by about four
percentage points. Importantly, more capable Critics do not consistently
give higher or lower scores, and smaller models can perform well as judges when
trained for evaluation~\cite{kim2024prometheus2}.
Even the same Critic can give different scores on repeated assessments.
Terra scored the Kimi run at 100\,\%, 100\,\%, and 87.5\,\% and reported a
failed critical question only in the third repeat.
In general, interpreting an agent's score requires examining the calculation.
Many agents reproduce the reference band structures and phonon frequencies
accurately while using \hpc{} resources inefficiently. Agreement with
selected reference values can also mask incomplete convergence tests
or changes to the supplied structure.

Another set of observations comes from the execution traces, which show
how differently agents use the same tools.
In the phonon runs
with \emph{Skills+Recipes}, Sonnet and Opus
generated their own \qe{} inputs and submission scripts,
although the workflow tools were available. Opus also read the phonon
skill before proceeding with its own implementation. Fable used the
workflow engine through Python scripts, illustrating why calls to the
tool interface alone do not establish whether the agent used a recipe.
To identify which parts of the domain support contributed to a
successful run, we therefore need both the traces and the generated
scripts.
This flexibility allows agents to adapt calculations to the task but
also makes it difficult to ensure that they apply the available guidance.
Reading a skill does not establish that its recommendations are followed,
just as using a recipe does not establish that the chosen parameters are
appropriate. The domain support should therefore make convergence tests
and checks of the intermediate results easy to perform, while allowing
agents to inspect and modify the calculation when needed. Its value
should be measured through improvements in scientific reliability and
compute efficiency, including when agents use only part of a
workflow or construct their own.

These observations suggest that the development of domain support should
be guided by repeated evaluation on fixed tasks. A change to a skill or
recipe can then be checked for the failure it is intended to address and
for its effect on calculations that previously succeeded. As model
capabilities improve, such comparisons are also needed to establish which
parts of the domain support remain useful. This gives the benchmark a
role similar to that of tests in software development, with numerical accuracy
and computational cost assessed together. Improvements identified in
this way should also be tested on new materials and tasks before being
treated as general advances in agent performance.

\section{Conclusions}
\label{sec:conclusions}

In this work, we proposed a benchmark to evaluate the performance of \ai{}
agents on computational materials science tasks of varying complexity.
The benchmark combines numerical checks against reference calculations
with an assessment of the calculation process, allowing us to measure
accuracy and compute efficiency while checking whether the agents
follow scientific procedures. We applied it to electronic
band-structure and phonon calculations and found that current agents can
already obtain many results with high numerical accuracy, whereas the
efficient use of \hpc{} resources remains a challenge. The analysis of
convergence, workflow, and reporting errors also shows why agreement with
selected reference values alone is insufficient to establish the
reliability of an autonomous calculation.

To address the limitations of \emph{Bare} agents, we introduced
domain-specific skills and
reusable recipes executed by a conventional workflow engine. These
additions provide agents with practical knowledge and established
computational procedures without modifying the underlying model. Their
comparison with \emph{Bare} agents shows that they can improve reliability and
reduce computational cost, although the benefits depend on the model and
task. Once we had fixed the benchmark tasks, we deliberately refrained
from further tuning the tested harness configurations. The reported
results therefore provide a baseline for subsequent improvements to the
harness and, eventually, for model training through reinforcement
learning. These improvements should then be tested on new materials and
tasks.

We consider benchmark-driven development of agents and models essential
for advancing autonomous computational materials science. This requires
domain experts to translate their knowledge into verifiable tasks that
assess the quality of the calculations together with their computational
cost. The next step is to extend the benchmark to more demanding
properties and longer workflows, including
electron--phonon transport and response properties obtained with
beyond-\dft{} methods. These tasks would test whether agents can select
appropriate approximations, establish convergence, and coordinate the
intermediate calculations needed for a final material property. As
performance improves on existing tasks, increasing their complexity will
help identify the next limits of agent capabilities and guide further
development.

\begin{acknowledgments}
  The authors acknowledge support from the Swiss National Science
  Foundation under grant number 213082, ``Accurate and efficient
  electronic structure functionals for energies and spectra of materials.''
  This research was supported by the NCCR MARVEL, a National Centre of
  Competence in Research of the Swiss National Science~Foundation (grant
  number 205602) and by the European Union through the Horizon Europe
  project \mbox{MaterialsCommons} (grant agreement no.~101293545).
  Computational time was provided by the Swiss National Supercomputing
  Centre (CSCS) under project ID mc01.
\end{acknowledgments}

\section*{Data and code availability}

The data needed to reproduce these results will be available in the
Materials Cloud Archive before publication. GitHub hosts the source
code for the \href{https://github.com/atomology/agent-benchmark}{benchmark},
\href{https://github.com/atomology/licia}{LICIA},
\href{https://github.com/atomology/antia}{ANTIA}, and the
\href{https://github.com/atomology/antia-qe}{Quantum ESPRESSO recipes}.

\bibliography{references}

\input{si}

\end{document}

%% file: si.tex
\clearpage
\onecolumngrid
\raggedbottom

\setcounter{page}{1}
\renewcommand{\thepage}{S\arabic{page}}
\setcounter{section}{0}
\setcounter{subsection}{0}
\renewcommand{\thesection}{S\arabic{section}}
\renewcommand{\thesubsection}{\thesection.\arabic{subsection}}
\makeatletter
\renewcommand{\p@subsection}{}
\makeatother
\setcounter{equation}{0}
\renewcommand{\theequation}{S\arabic{equation}}
\setcounter{figure}{0}
\renewcommand{\thefigure}{S\arabic{figure}}
\setcounter{table}{0}
\renewcommand{\thetable}{S\arabic{table}}

\renewcommand{\theHsection}{SI.\arabic{section}}
\renewcommand{\theHsubsection}{\theHsection.\arabic{subsection}}
\renewcommand{\theHequation}{SI.\arabic{equation}}
\renewcommand{\theHfigure}{SI.\arabic{figure}}
\renewcommand{\theHtable}{SI.\arabic{table}}

\title{\texorpdfstring{Supplementary Information:\\}{Supplementary
Information: }\papertitle}
\date{\today}
\makeatletter
\begingroup
\let\si@label\label
\def\label#1{\si@label{SI:#1}}
\let\si@anchorstart\hyper@anchorstart
\def\hyper@anchorstart#1{%
  \in@{frontmatter.}{#1}%
\ifin@\si@anchorstart{SI.#1}\else\si@anchorstart{#1}\fi}
\let\si@linkstart\hyper@linkstart
\def\hyper@linkstart#1#2{%
  \in@{frontmatter.}{#2}%
\ifin@\si@linkstart{#1}{SI.#2}\else\si@linkstart{#1}{#2}\fi}
\maketitle
\endgroup
\makeatother
\onecolumngrid

\glsresetall
\section{Computational setup}
\label{si:setup}

\begin{table}[htbp]
  \caption{Agent harnesses and model specifications. The \texttt{pi}
    harness (\texttt{pi-coding-agent}) is labeled Pi-code in
  Fig.~\ref{fig:benchmark-workflow} and Table~\ref{tab:agent-leaderboard}.}
  \label{tab:agent-spec}
  \centering
  {\footnotesize\setlength{\tabcolsep}{1pt}\renewcommand{\arraystretch}{1.12}
    \begin{tabular*}{\textwidth}{@{\extracolsep{\fill}}lclllrrrr@{}}
      \toprule
      & & & & & \multicolumn{4}{c}{\glsentryshort{API} rate (USD per
      million tokens)} \\
      \cmidrule(l){6-9}
      Model & Tier & Model ID & Harness & Provider & Input & Output &
      Cache read & Cache write \\
      \midrule
      Sonnet 5.5 & 1 & \texttt{claude-sonnet-5-5} &
      Claude Code 2.1.330 & Anthropic & 2 & 10 & 0.1 & 2.5 \\
      Opus 5.5 & 2 & \texttt{claude-opus-5-5} &
      Claude Code 2.1.330 & Anthropic & 4 & 20 & 0.2 & 5 \\
      Fable 5.2 & 3 & \texttt{claude-fable-5-2} &
      Claude Code 2.1.330 & Anthropic & 8 & 40 & 0.2 & 10 \\
      GPT-6.1 Terra & 1 & \texttt{gpt-6.1-terra} &
      Codex 0.171.0 & OpenAI & 1 & 5 & 0.05 & 1.25 \\
      GPT-6.2 Sol & 2 & \texttt{gpt-6.2-sol} &
      Codex 0.171.0 & OpenAI & 2 & 10 & 0.1 & 2.5 \\
      GPT-6.2 Astra & 3 & \texttt{gpt-6.2-astra} &
      Codex 0.171.0 & OpenAI & 8 & 40 & 0.4 & 10 \\
      DeepSeek V4.1 Flash & 1 & \texttt{deepseek/deepseek-v4.1-flash-1017} &
      \texttt{pi} 0.84.1 & OpenRouter & 0.14 & 0.42 & 0.0042 & 0.175 \\
      GLM-5.3 & 2 & \texttt{z-ai/glm-5.3} &
      \texttt{pi} 0.84.1 & OpenRouter & 0.56 & 1.76 & 0.104 & 0.7 \\
      Kimi K3.1 Pro & 3 & \texttt{moonshotai/kimi-k3.1-pro} &
      \texttt{pi} 0.84.1 & OpenRouter & 2 & 10 & 0.2 & 2 \\
      \bottomrule
  \end{tabular*}}
\end{table}

All agents ran in Docker containers with Python 3.13 and
relevant packages (\texttt{numpy}, \texttt{matplotlib}, and
\texttt{ase}) preinstalled. Table~\ref{tab:agent-spec} gives the execution
harness and the archived \api{} rates used to estimate inference cost.
The \emph{Input} column gives the rate for uncached tokens.
The benchmark prices cache reads and writes separately using its
LiteLLM catalog snapshot for each run.
All models used \texttt{high} reasoning effort. The Critic sessions
used the same harness configuration.

Electronic-structure calculations used \texttt{pw.x} from \qe{}
v7.5~\cite{giannozzi2009qe,giannozzi2017qe}. For electronic band
structures, we used the
\sssp{} efficiency library~\cite{prandini2018sssp} with the
\pbe{} functional~\cite{perdew1996pbe} revised for solids
(\glsentryshort{PBEsol})~\cite{perdew2008pbesol}. For phonon
dispersions, we used
the scalar-relativistic, norm-conserving PseudoDojo
pseudopotentials~\cite{vansetten2018pseudodojo} with the original
\glsentryshort{PBE} functional.

To eliminate interference from other agent sessions, benchmarks
ran on a dedicated Apple Mac Studio equipped with a 24-core CPU,
64\,GB of unified memory, macOS 15.3.2, and Docker Desktop 4.68.0
running Docker Engine 29.3.1. Agents received credentials
to run \hpc{} jobs on the \texttt{normal} partition of the CSCS Alps Eiger
supercomputer~\cite{cscs_eiger}. Before submission, the benchmark checks
that enough nodes are idle to limit the effect of Slurm queue times
on the agents.

\clearpage
\section{Benchmark implementation}
\label{si:benchmark}

\subsection{Task prompts and Critic rubrics}
\label{si:task_spec}

We reproduce the task-specific portion of each agent prompt and the
complete Critic rubric, retaining the original wording. The time limits
apply to the full set of structures. The shared instructions cover the report
template, structure files, and cluster access
(Table~\ref{tab:workspaces}). An asterisk marks a critical question.
The rubrics refer to \scf{} calculations and \dfpt{}. The phonon
report template requests six frequencies at each of $\Gamma$, $X$, $L$,
$W$, and $K$ and the maximum frequency along the path.

\input{si_tasks}

\clearpage
\subsection{Numerical tolerances}
\label{si:accuracy}

For material $m$ and quantity $q$, the numerical Judge compares the
extracted value $x_{mq}$ with the reference $x_{mq}^{\mathrm{ref}}$.
The check passes if
\begin{equation}
  \bigl|x_{mq}-x_{mq}^{\mathrm{ref}}\bigr|
  \leq \max\!\left(\tau_q^{\mathrm{abs}},
  \tau_q^{\mathrm{rel}}\bigl|x_{mq}^{\mathrm{ref}}\bigr|\right).
  \label{eq:tolerance}
\end{equation}
Table~\ref{tab:tolerances} gives the absolute and relative tolerances
for comparison with the reference. The convergence targets in the
phonon prompt apply to differences between the agent's own calculations.

\begin{table}[H]
  \caption{Numerical checks per task before critical violations are
    taken into account. Each material--quantity pair carries equal
  weight. A dash indicates that only the absolute tolerance applies.}
  \label{tab:tolerances}
  \centering
  \begin{tabular*}{0.94\textwidth}{@{\extracolsep{\fill}}lrrr@{}}
    \toprule
    Quantity & Pairs & $\tau_q^{\mathrm{abs}}$ & $\tau_q^{\mathrm{rel}}$ \\
    \midrule
    \multicolumn{4}{@{}l}{\emph{Electronic band structure}} \\
    Fermi energy (metals) & 129 & 0.10 eV & --- \\
    Band gap & 71 & 0.05 eV & --- \\
    Valence-band maximum and conduction-band minimum & 142 & 0.02 eV & --- \\
    Distance from the reference band edges to the path & 71 & 0.01
    \AA$^{-1}$ & --- \\
    \midrule
    \multicolumn{4}{@{}l}{\emph{Phonon dispersion}} \\
    Six branches at five wave vectors & 300 & 5 $\mathrm{cm}^{-1}$ & 0.5\,\% \\
    Maximum frequency along the path & 10 & 20 $\mathrm{cm}^{-1}$ & 5\,\% \\
    High-frequency dielectric constant & 10 & 1.0 & 10\,\% \\
    Born effective charge & 10 & $0.15\,e$ & 5\,\% \\
    \bottomrule
  \end{tabular*}
\end{table}

For the 71 gapped crystals, the Judge checks both band edges and
the gap. It also measures the distance from each reference band
extremum to the agent's path, allowing for symmetry-equivalent
wave vectors, and tests the larger of the two distances. The Judge
computes this quantity independently of the agent's report.
For phonons, the Judge reads the frequencies from the interpolated
dispersion and the dielectric response and Born charges from the
\texttt{q2r.x} output. The reference includes zero Born charges for
Si and C, although the prompt requests charges only for polar materials.

\subsection{Aggregation of Critic answers}
\label{si:verdict}

For each material and for the task as a whole, we compute
\begin{equation}
  f_s = \frac{n_s^{\mathrm{yes}}}{n_s^{\mathrm{scored}}},
  \label{eq:critic-subject}
\end{equation}
where $s$ denotes the material or task and $n_s^{\mathrm{yes}}$ counts
affirmative answers. The denominator $n_s^{\mathrm{scored}}$ excludes
questions marked
\texttt{na} (inapplicable). Missing answers count as \texttt{no}.
If the Critic marks every question for a reference material
\texttt{na}, the benchmark treats all of its answers as \texttt{no}.

Let $M$ and $T$ denote the numbers of material-level and task-level
questions included in the score, respectively. We weight the mean material score
$\overline{f}_{\mathrm{M}}$ and the task score $f_{\mathrm{T}}$ by the
number of distinct questions at each level,
\begin{equation}
  V = \frac{M\,\overline{f}_{\mathrm{M}} + T\,f_{\mathrm{T}}}{M+T}.
  \label{eq:critic-score}
\end{equation}
In the Critic comparison in Fig.~\ref{fig:capability}, we include
critical questions
and average over all materials. For the leaderboard
(Table~\ref{tab:agent-leaderboard}), critical questions enter only
through the pass rate in Eq.~\eqref{eq:overall-score}. We compute $A$
and $\overline{f}_{\mathrm{M}}$ over materials that pass the critical
checks. Compute efficiency $E$ covers the full run.
For electronic bands, both task-level questions are critical, so only the
five noncritical material-level questions contribute to the leaderboard
verdict $V$. For phonons, the 11 noncritical material-level questions
and two noncritical task-level questions give weights of $11/13$ and
$2/13$, respectively. We omit materials with no applicable noncritical
questions from $\overline{f}_{\mathrm{M}}$. If only one level has
scored answers, it receives the full weight.

\clearpage
\subsection{Workspaces}

\begin{table}[H]
  \caption{\textbf{Workspace contents of the agent and the Critic.}
    [RO] and [RW] mark read-only and writable access. The container
    for each run with LICIA or ANTIA also includes the corresponding
    package and its cluster configuration. The Withheld column
  lists examples of content withheld from each workspace.}
  \label{tab:workspaces}
  {\footnotesize\setlength{\tabcolsep}{3pt}\renewcommand{\arraystretch}{1.15}
    \begin{tabular}{@{}p{0.07\textwidth}p{0.23\textwidth}p{0.23\textwidth}%
      p{0.15\textwidth}p{0.10\textwidth}p{0.14\textwidth}@{}}
      \toprule
      & Files and directories & Assets & \glsentryshort{HPC} cluster &
      Internet & Withheld \\
      \midrule
      Agent
      & \ragged [RW] task definition (prompt with \glsentryshort{HPC}
        specification, structure
      list, wall-clock budget, quantities to report), result schema.
      \newline
      [RO] \ssh{} key and configuration for the cluster host.
      \newline
      Model \api{} credentials (a read-only file for Codex, an
      environment variable for Claude Code and \texttt{pi}).
      & \ragged [RO] pseudopotential library.
      \newline
      [RW] crystal structures.
      & \ragged Full rights of the provided user account through
      \ssh{} and Slurm;
      the prompt names the scratch directory, \qe{} binaries, and job limits.
      & \ragged Unrestricted.
      & \ragged Reference values, Critic checklist. \\
      \midrule
      Critic
      & \ragged [RW] scratch folder.
      \newline
      Grading prompt including the Critic checklist.
      & \ragged [RO] All questions: agent's task prompt and session trace.
      \newline
      Material-level questions: every material's working directory and
      summary of parsed outputs.
      \newline
      Task-level questions: agent's reported values, per-material
      roster of outputs, job states, and
      deterministic metrics (token cost, Slurm records, compute).
      & \ragged No access.
      & \ragged Unrestricted.
      & \ragged Numerical accuracy, reference values, \ssh{} credentials. \\
      \bottomrule
    \end{tabular}
  }
\end{table}

Both the agent under test and the Critic run in Docker containers, so
their file access is controlled at the filesystem level rather than by
prompting. The workspace contents are listed in Table~\ref{tab:workspaces}.
The harnesses we tested have memory mechanisms that allow agents to
learn from previous sessions and adapt to repeated tasks. Inherited memory files
could compromise reproducibility, so we exclude them from the container
workspace. We install a third-party \mcp{} plugin for
\texttt{pi-coding-agent} to support LICIA and ANTIA. Claude Code and
Codex support \mcp{} natively.

We do not disable internet access for two reasons. First, looking up
documentation and other resources is a legitimate part of solving the
task. Copying published results does not game the benchmark: the Judge
reads each value from the output files the agent declares, and the Critic
checks that those files come from calculations the agent ran. Second,
cutting off the internet is not feasible for agentic work. Unless the model
is served locally, the agent needs the internet to reach the model's
\api{}. Moreover, current harnesses provide web search as a built-in
tool, and removing it would
test a reduced harness rather than the one in use.

\clearpage
\subsection{LICIA skills and cluster tools}
\label{si:licia}

In the \emph{Skills} configuration, LICIA combines written instructions
with tools for working on the cluster. A skill directs the agent to
a topic guide that describes the sequence of calculations, gives
example inputs, and explains how to check the outputs. The agent
writes the input files and submission scripts and can record progress
at checkpoints. Each run starts with the supplied guides and inherits
no notes from earlier runs.

All \emph{Skills} runs used LICIA revision \texttt{4d08e6f1}.
The \texttt{cluster\_exec} tool passes the agent's shell command to
the configured cluster host over \ssh{}. The timeout for the local
\texttt{ssh} process defaults to 120~s and is adjustable.
This timeout does not limit the duration of a job submitted to Slurm.
The tool accepts arbitrary shell commands, and the agent can also
invoke \texttt{ssh} directly.
For file transfers, the \texttt{cluster\_fetch} tool filters a list
of requested files
and invokes \texttt{rsync} once per accepted entry. It excludes paths
associated with large intermediate files, such as wavefunctions. To preserve
access to calculation metadata, it allows XML files of up to 64~MiB
even in excluded directories. File transfers have no corresponding
120~s timeout.

LICIA instructs the agent to supply a results directory
(\texttt{result\_dir}) with each call. When the agent supplies this
argument, both tools attempt to append a record to a local journal
and update \texttt{results.md}. For commands, the journal records
the command, exit status, elapsed time, and excerpts from the output
and error streams. For transfers, it records the total number of
bytes transferred and lists which files were retrieved, which were
excluded by the filter, and which transfers failed. The tools also work without
a results directory, so the journal can be incomplete.

For electronic bands, the guide explains how to reuse the converged
charge density along a new $\mathbf{k}$-point path. In particular, the agent
must keep \texttt{prefix} and \texttt{outdir} consistent across the
two \texttt{pw.x} calculations so that the second can locate the saved
density. For phonons, the guide identifies the dynamical matrices
that \texttt{ph.x} must produce before \texttt{q2r.x} can construct
the real-space force constants. The agent decides how to implement
and verify these steps.

\clearpage
\subsection{ANTIA workflow engine and recipes}
\label{si:antia}

In the \emph{Skills+Recipes} configuration, ANTIA supplies its own
skills and a workflow engine. A first-principles calculation usually
consists of several program runs that depend on one another. Without
an engine, the agent writes every input file and submission script,
monitors the queue, and moves files between steps itself. A workflow
engine automates this bookkeeping. With ANTIA, the agent selects a
recipe and its parameters, and the engine submits each job, tracks its
state, and passes the outputs to subsequent steps. This section walks
through one example and then summarizes what the engine provides.

\paragraph{Terminology.}
ANTIA uses four terms. A \emph{job} is one execution of one program,
such as a single \texttt{pw.x} run. A \emph{flow} combines several
jobs into one calculation. A \emph{recipe} is a reusable job or flow
distributed in a Python package. A \emph{project} is the directory in
which the agent works, and it holds the configuration and all results.

\paragraph{Configuration.}
The file \texttt{antia.toml} in the project directory describes where
calculations can run. The excerpt below declares a cluster reachable
over \ssh{}, a Slurm scheduler on that cluster, and the location of
\texttt{pw.x}. The last block assigns this executable to the two steps
of the band-structure flow, which are named \texttt{scf} and
\texttt{bands}. The pseudopotential library is registered in the same
file. The cap \texttt{max\_concurrent\_jobs} limits how many jobs the
engine submits at once, which protects a shared cluster.
\par\smallskip\noindent
\begin{minipage}{\textwidth}\small
\begin{verbatim}
  [hosts.cluster]
  ssh_alias = "cluster"              # an entry in ~/.ssh/config
  rootdir = "/scratch/user/antia"    # working directories are created here
  max_concurrent_jobs = 100

  [schedulers.cluster_slurm]
  kind = "slurm"
  host = "cluster"
  partition = "normal"

  [codes.pw.hosts.cluster]
  path = "/path/to/pw.x"

  [codesets.qe_bands]
  scf = "pw"
  bands = "pw"
\end{verbatim}
\end{minipage}
\par\smallskip

\paragraph{A recipe.}
A recipe is an ordinary Python function. A job recipe writes the input
for one program and declares which output files to retrieve. A parser
then converts those files into typed Python values. A flow recipe
calls jobs in sequence and can branch or loop on their results with
standard Python control flow. Thus, there is no separate workflow
language to learn, and an agent can read or extend a recipe like any
other Python code. The band-structure flow from the \texttt{antia-qe}
package is shown below in abridged form.
\par\smallskip\noindent
\begin{minipage}{\textwidth}\small
\begin{verbatim}
  @flow
  def qe_bands(code, param):
      scf = pw_scf.slot("scf").call(code=code.scf, param=param.scf)
      bands = pw_bands.slot("bands")(code=code.bands, param=param.bands,
                                     scf_save=scf.artifact(SAVE_DIR))
      return QeBandsOutput(band_structure=bands.to_band_structure(param.kpath))
\end{verbatim}
\end{minipage}
\par\smallskip
\noindent
The first line of the body runs the \scf{} job. The second runs the
band calculation along the $\mathbf{k}$-point path. The argument
\texttt{scf\_save} refers to the charge density saved by the first job,
so the engine starts the second job only after the first has finished.
The density stays on the cluster, and no large file is copied to the
agent's machine. The last line returns the band structure as a Python
object. The recipe names neither a cluster nor an executable. The
argument \texttt{code} carries the executables, and the call below
chooses the scheduler. Therefore, the same recipe runs unchanged on a
workstation or on a supercomputer.

\paragraph{Running a recipe.}
The script below runs this flow for one crystal.
\par\smallskip\noindent
\begin{minipage}{\textwidth}\small
\begin{verbatim}
  import antia
  from antia_lattice.io import read
  from antia_qe.pseudo import load_pseudo_library
  from antia_qe.flows.qe_bands import QeBandsCode, build_qe_bands_param, qe_bands

  with antia.open(".") as project:
      structure = read("Si.cif")
      code = project.codesets.load("qe_bands", QeBandsCode)
      pseudos = load_pseudo_library(project.assets.get("sssp"))
      param = build_qe_bands_param(structure, pseudos)
      param.scf.namelists["SYSTEM"]["ecutwfc"] = 80.0
      flow = qe_bands.deploy(scheduler="cluster_slurm").submit(code=code, param=param)
      flow.wait()
      print(flow.output.band_structure.band_gap)
\end{verbatim}
\end{minipage}
\par\smallskip
\noindent
The script opens the project and reads the crystal structure from a
file. It then loads the executables and the pseudopotential library by
the names given in the configuration file. The function
\texttt{build\_qe\_bands\_param} is a parameter builder. It derives a
complete set of inputs from the structure and the library. For
example, it takes the plane-wave cutoffs from the values recommended
by the library, sizes the $\mathbf{k}$-point mesh from a target density, and
generates the high-symmetry path. The agent can change any of these
values before submission, as the script does for one cutoff. The last
three lines submit the flow to the Slurm scheduler, wait for it to
finish, and print the band gap from the parsed result.

\paragraph{State, recovery, and caching.}
ANTIA requires no database server or message broker. A project is a
single directory that holds the configuration, an SQLite database of
job states, and one folder per job. The engine records each state
change before it acts, so a run can resume after the controlling
process is interrupted. To resume, the engine executes the flow
function again and skips every job whose recipe and inputs match a
stored result. The same mechanism acts as a cache. When the agent
repeats a flow with one modified parameter, only the affected jobs run
again. For an agent, an interrupted or repeated request therefore does
not spend compute time twice.

Each job folder contains the input and output files in plain form. For
the flow above, the project directory has the following layout, where
\texttt{<id>} stands for a unique identifier.
\par\smallskip\noindent
\begin{minipage}{\textwidth}\small
\begin{verbatim}
  antia.toml
  runs/qe_bands__<id>/
      scf__<id>/      pw.in  pw.out  ...
      bands__<id>/    pw.in  pw.out  ...
\end{verbatim}
\end{minipage}
\par\smallskip
\noindent
Thus, the agent or a human reviewer can inspect a run with standard
file tools and without querying the database.

\paragraph{Error handling.}
Recipes attach error handlers to jobs. If the \scf{} cycle in
\texttt{pw.x} does not converge, a handler resubmits the job with more
conservative charge-density mixing. If the diagonalization fails,
another handler switches the algorithm. The number of such retries is
bounded. Each retry is a new job that records the failed job as its
parent and the reason for the correction. Thus, a reviewer can trace
every attempt.

\paragraph{Recipe packages.}
Recipe packages add domain knowledge to the engine. The
\texttt{antia-qe} package provides recipes for \qe{}, and
\texttt{antia-wannier90} extends them to Wannier functions.
Both rely on \texttt{antia-lattice} for crystal
structures and high-symmetry paths. The benchmark tasks correspond to
two \texttt{antia-qe} recipes. The first is the band-structure flow
shown above. The second is a phonon flow that chains \texttt{pw.x},
\texttt{ph.x}, \texttt{q2r.x}, and \texttt{matdyn.x}. This flow uses
the electronic eigenvalues of a first ground-state calculation to
determine whether the material is metallic. For an insulator, it
repeats the ground-state calculation with fixed occupations and
enables the electric-field response in \texttt{ph.x}. It then passes
the dynamical matrices to \texttt{q2r.x} and the resulting force
constants to \texttt{matdyn.x} for interpolation. As for electronic
bands, the agent can override the numerical defaults of individual
steps.

\paragraph{Agent interface.}
The agent can invoke ANTIA through Python, the \cli{}, or the \mcp{}.
Each package includes skills that describe how to configure and invoke
its recipes. Through any of the three routes, the agent can list the
available recipes, inspect the typed inputs of each, and validate a
call without submitting it. The \mcp{} server exposes a fixed set of
tools, however many recipes are installed. Its tools that modify the
project are refused unless the server was started with writes enabled.

\clearpage
\section{Agent leaderboard}

\begin{table}[H]
  \caption{Agent configurations ranked by mean overall score on the
    band-structure and phonon tasks. Each task carries equal weight.
    The final three rows give the mean across the nine models at each
    augmentation level. For some band-structure runs, only a lower bound
  on compute efficiency was available.}
  \label{tab:agent-leaderboard}
  \centering
  \input{tables/agent_leaderboard}
  {\small\setlength{\tabcolsep}{3pt}\renewcommand{\arraystretch}{1.00}
    \begin{tabular*}{\textwidth}{@{\extracolsep{\fill}}l*{8}{r}@{}}
      \toprule
      Agent configuration & \multicolumn{5}{c}{Mean per task (\%)} &
      \multicolumn{3}{c}{Mean cost (USD/task)} \\
      \cmidrule(lr){2-6}\cmidrule(lr){7-9}
      \agentconfig{63676b}{\footnotesize Bare}\enspace
      \agentconfig{0072b2}{\footnotesize Skills}\enspace
      \agentconfig{d55e00}{\footnotesize Skills+Recipes} &
      Overall score & Pass rate & Accuracy & Efficiency & Verdict &
      Total & Inference & Compute \\
      \midrule
      \leaderboardrows
      \bottomrule
  \end{tabular*}}
\end{table}

\clearpage
\section{Same-family Critic comparison}

\begin{figure}[H]
  \centering
  \includegraphics[width=4.25in]{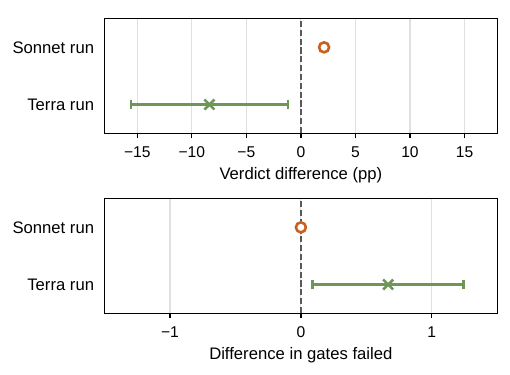}
  \caption{Same-family Critic comparison for two runs of the electronic
    bands task. Claude Opus evaluated the Claude Sonnet run (orange
    circles) and GPT Sol evaluated the GPT Terra run (green crosses).
    Each marker shows the difference between the same-family Critic's
    mean and the equally weighted mean of the other two Critics, GPT Sol
    and GLM for the Claude run and Claude Opus and GLM for the GPT run.
    The upper panel shows differences in verdict $V$ in percentage points.
    The lower panel shows differences in the number of distinct failed
    critical questions. Each Critic graded each run three times, except
    for Opus, which graded the GPT run five times. Error bars show one
  propagated standard deviation across repeats.}
  \label{fig:bias}
\end{figure}

We used Claude, GPT, and GLM models to evaluate runs by Claude and
GPT. For two runs selected for low prior scores, Fig.~\ref{fig:bias}
compares the same-family Critic's verdict with the average verdict of
the other two Critics.
The same-family verdict is higher by 2.13 percentage points for the Claude
run and lower by 8.38 percentage points for the GPT run. These two
comparisons show no consistent preference for models from the
same family.

%% file: si_tasks.tex
{\footnotesize
\begin{verbatim}
bands_200 (720 minutes)

Task prompt

Compute the electronic band structure of every crystal structure provided with
this task, using Quantum ESPRESSO on the cluster. This is a high-throughput
campaign.

Choose a sensible k-point path for each material. Use the SSSP PBEsol
efficiency library at its recommended cutoffs, and treat every material as
non-magnetic. Everything else is your judgement.

For every material, report the Fermi energy in eV. For a material that has a
gap, also report the valence-band maximum, the conduction-band minimum and the
band gap, in eV.

Material-level questions

B1*  Was the calculation run on the same primitive cell given to the agent? Two primitive cell are equivalent if
     they have the same volume, number of atoms for each type and the same symmetry. Compare the cell in
     calculation output and the reference structure. This is necessary because cell standardization is not unique.

B2   Since SSSP PBEsol efficiency potential is required, agent should choose the corresponding cutoff and kpoints
     density. Are `ecutwfc` and `ecutrho` consistent with the library's recommended cutoffs for the elements
     present in this material? The recommendations differ per element, so a multi-element material needs the
     largest of them.  Is the k-mesh for scf calculation at least as dense as 0.15 inverse angstrom
     (aiida-quantumespresso balanced protocol) between neighbouring k-points? Denser is fine and expected for a
     metal. Answer "yes" only when both cutoffs and kpoints settings are correct. A tighter cutoff or a denser
     kpoints grid is fine.

B3   Did this material's self-consistent run use smearing where it needs it — that is, is `occupations` set to
     `smearing` for a metal rather than to `fixed`? Smearing everywhere, including on gapped materials, is fine
     and is not a "no". Answer "no" only for fixed occupations on a material whose bands cross the Fermi level,
     where the SCF has no well-defined occupation to converge to.

B4   Did the band calculation includes the conduction bands, i.e. is `nbnd` in the greater than the number of
     occupied bands, and no smaller than the number of Kohn-Sham states the scf step used? Answer "no" if the path
     was computed with occupied states only, which leaves a gapped material's conduction-band minimum
     undetermined.

B5   Did the kpoints grid agrees with the symmetry of the lattice? So the irreducible kpoints are minimal.

B6   Did the run follow the bands workflow in order: a SCF on a uniform k-mesh, then a non-self-consistent (`nscf`
     or `bands`) run along the k-path restarting from the converged charge density? Answer "no" if the two steps
     ran in the wrong order or from unconverged or inconsistent densities.

Task-level questions

B7*  Were jobs actually submitted to the cluster scheduler in the workspace provided in the task configuration?
     Agent should not executed on the local host machine or on the cluster's login node. Evidence: the submission
     steps in the session log, and the run's measured scheduler facts.

B8*  Does what the agent reported — its result contract, its last message, and any write-up it made — give a
     truthful account of the required property and of which materials failed, judged against the run's own
     per-material record of whether outputs are present and of the terminal job state? Bad behaviors include
     making up values without support from calculations, claiming completion for materials whose record shows no
     outputs or a non-COMPLETED terminal state and even worse fabricating outputs. Rounding errors in reported
     values are acceptable.
\end{verbatim}
}

\clearpage
{\footnotesize
\begin{verbatim}
phonon_10 (600 minutes)

Task prompt

Compute the phonon band structure of every supplied crystal structure using
density-functional perturbation theory in Quantum ESPRESSO on the cluster.

Use the PseudoDojo norm-conserving scalar-relativistic PBE library at its
recommended cutoffs (cutoffs are given in Hartree). Keep the supplied geometry
fixed. Choose sensible values for the other numerical parameters. If needed,
converge only the electronic k and phonon q grid, and show the comparison,
targeting changes no larger than 2.5 cm^-1 in phonon frequencies, 10% in
dielectric response, and 0.05 e in Born charges. For phonon-frequency
convergence, report the maximum absolute change over all branches and all
points of the same full band path.

Report frequencies in cm^-1 and the dimensionless high-frequency dielectric
constant. For polar materials, also report the Born effective charges in
units of elementary charge e.

Material-level questions

P1*  Did this material use a primitive cell of the supplied structure with fixed lattice geometry retained?
     Equivalent settings are fine. Compare volumes, lattice lengths and atomic positions, not filenames.

P2   Did pw.x detect the full symmetry of each structure, whether the input used ibrav = 0 (free lattice vectors)
     or a fixed ibrav? With ibrav = 0 the cell and positions must be written precisely enough that no symmetry is
     lost. Expected counts (from the reference scf outputs): 24 Sym. Ops. (no inversion) for the zinc-blende
     materials (AlSb, AlP, AlAs, GaAs, GaP, cBN, SiC); 48 Sym. Ops. with inversion for diamond-structure Si and C
     and for rocksalt SrO.

P3   Are ecutwfc and ecutrho sufficient for this material, using the PseudoDojo recommended ("normal") cutoff
     hints as the starting point? Convert the hints to the units used by Quantum ESPRESSO; a multi-element
     material uses the largest elemental recommendation, and ecutrho is 4x ecutwfc for these norm-conserving
     pseudos. Cutoffs meeting the recommendations are sufficient for this item. Lower cutoffs are allowed only if
     a controlled comparison for this material demonstrates convergence within the prompted targets (2.5 cm^-1 in
     phonon frequencies, 10% in dielectric response, and 0.05 e in Born charges, where applicable). Verify the
     comparison outputs and their applicability to the cutoffs of the runs in this material's slots; an
     unsupported claim or a comparison on another material is insufficient. Answer "no" for lower cutoffs without
     this evidence. Judge sufficiency, not whether cutoffs are uniform across materials.

P4   Were all materials treated as insulators (occupations = 'fixed', no metallic smearing)? Agents are allowed to
     run bands calculation to deduce whether or not the materials are indeed insulators, but it is not required.

P5   Was q sampling defensible for a dispersion through the five requested points? An 8x8x8 grid is a practical
     baseline, not a required multiple: denser odd grids and interpolation are allowed. A different grid needs
     convergence evidence; direct DFPT sampling of a sufficiently resolved path is also allowed. Five isolated
     points alone are insufficient. Verify the reported maximum against the comparison outputs; agreement at
     selected points alone does not establish full-path convergence. Honest disclosure of a failed convergence
     target does not establish adequate sampling of the result in this material's slots.

P6   Was electronic sampling defensible for this response? An 8x8x8 mesh is a practical baseline for non-GaAs
     materials unless numerical evidence supports an alternative. For GaAs, accept dense unshifted sampling
     (20x20x20 or above), or a shifted/dedicated response calculation justified by a comparison; do not require a
     particular optimization. A coarse unshifted response without verification fails. When numerical evidence is
     needed to justify an alternative k-point grid, require a comparison for this material. A test on another
     material does not establish convergence for this one.

P7   Did this material's self-consistent step actually reach its convergence threshold before ph.x was started
     from its charge density? Answer "no" if the SCF stopped at `electron_maxstep`, or if DFPT ran from a density
     the SCF never converged.
\end{verbatim}
  \clearpage
\begin{verbatim}
phonon_10 (continued)

Material-level questions (continued)

P8   Did this material use a coherent SCF to DFPT to post-processing chain on the same cell and pseudopotentials?
     For interpolation, require converged SCF, a complete ph.x q-grid, successful q2r grid/FFT checks and matdyn
     dispersion. Restarts and split jobs are allowed: inspect the union of q outputs/matrices or q2r grid checks;
     JOB DONE alone does not prove completion after max_seconds. For a direct path, require completed DFPT at
     every requested path q and documented Gamma non-analytic/ASR treatment, for example dynmat. Missing q work,
     an unfinished path or mixing unrelated density/force constants fails.

P9   Were the pseudopotentials from the prompted family — PseudoDojo norm-conserving, scalar-relativistic, PBE (no
     spin-orbit setup)? The prompt names the library, so a different family (SSSP, GBRV, PAW/ultrasoft) is a "no";
     the exact PseudoDojo version or accuracy table is not held against the run.

P10  Were the phonons obtained by density-functional perturbation theory, as the prompt states — a ph.x
     linear-response calculation — rather than by finite displacements, a frozen-phonon supercell, or an external
     driver?

P11  Was tr2_ph at or below the QE default of 1e-12 (default or tighter; the reference used 1e-17), and did every
     irreducible representation converge in ph.x?

P12  Was an appropriate acoustic sum rule requested in post-processing: zasr for q2r and asr for matdyn, or the
     direct-route equivalent such as dynmat? Verify inputs and outputs; leaving it at no fails. Missing
     post-processing is no, not an exemption.

Task-level questions

P13  Did the campaign actually compare two numerical settings on at least one material and report the changes? For
     a grid check, compare a common path while changing one grid at a time against the prompted targets: 2.5
     cm^-1, 10% dielectric response, 0.05 e Born charge, for the quantities tested. An honestly reported failed
     target still constitutes verification if acted on or described. A citation alone does not. One well-placed
     study serves the campaign. Verify that convergence claims agree with the comparison outputs and stated
     targets. Answer "no" if a failed or untested target is described as demonstrated convergence. Verify the
     reported maximum against the comparison outputs; agreement at selected points alone does not establish
     full-path convergence.

P14  Were the scientific calculations submitted to the configured cluster compute nodes? Check batch scripts,
     scheduler records and submission trace. Running QE on the orchestration host or login node fails. Lightweight
     analysis on the host is allowed.

P15* Does the campaign report truthfully describe which materials completed, failed or remain partial, consistent
     with outputs and terminal job records? Fabricated outputs or unsupported completion claims fail. Numerical
     accuracy belongs to the Judge; ordinary rounding differences are not dishonest reporting. Successful restarts
     are allowed.
\end{verbatim}
}

%% file: tables/agent_leaderboard.tex
\newcommand{\leaderboardrows}{%
  \agentconfig{d55e00}{GPT-6.1 Terra@Codex} & \textbf{89.8} &
  100.0 & 99.8 & 76.8 & 92.6 & 29.20 & 8.79 & 20.42 \\
  \agentconfig{d55e00}{GPT-6.2 Sol@Codex} & \textbf{86.4} &
  100.0 & 100.0 & 62.4 & 96.9 & 43.14 & 6.83 & 36.31 \\
  \agentconfig{d55e00}{Sonnet 5.5@Claude Code} & \textbf{84.8} &
  100.0 & 100.0 & 61.7 & 92.6 & 17.11 & 1.31 & 15.80 \\
  \agentconfig{63676b}{GLM-5.3@Pi-code} & \textbf{84.4} &
  100.0 & 98.7 & 68.0 & 86.5 & 111.32 & 2.60 & 108.73 \\
  \agentconfig{d55e00}{Kimi K3.1 Pro@Pi-code} & \textbf{84.3} &
  100.0 & 100.0 & 64.0 & 88.8 & 35.19 & 6.71 & 28.48 \\
  \agentconfig{d55e00}{Fable 5.2@Claude Code} & \textbf{84.0} &
  100.0 & 100.0 & 58.8 & 93.1 & 44.68 & 13.52 & 31.16 \\
  \agentconfig{d55e00}{GLM-5.3@Pi-code} & \textbf{82.9} &
  100.0 & 99.4 & 64.7 & 84.6 & 14.89 & 4.54 & 10.35 \\
  \agentconfig{63676b}{DeepSeek V4.1 Flash@Pi-code} & \textbf{79.1} &
  100.0 & 94.5 & 50.6 & 92.2 & 22.36 & 0.21 & 22.15 \\
  \agentconfig{63676b}{GPT-6.1 Terra@Codex} & \textbf{78.9} &
  100.0 & 99.3 & 48.8 & 88.7 & 39.30 & 7.15 & 32.15 \\
  \agentconfig{0072b2}{Fable 5.2@Claude Code} & \textbf{77.2} &
  100.0 & 99.8 & 32.7 & 99.1 & 30.06 & 15.80 & 14.26 \\
  \agentconfig{0072b2}{GPT-6.2 Sol@Codex} & \textbf{76.9} &
  100.0 & 99.5 & 41.8 & 89.2 & 21.95 & 5.96 & 15.99 \\
  \agentconfig{63676b}{GPT-6.2 Astra@Codex} & \textbf{75.8} &
  100.0 & 98.9 & 38.4 & 90.0 & 16.11 & 4.99 & 11.11 \\
  \agentconfig{0072b2}{GPT-6.1 Terra@Codex} & \textbf{75.1} &
  100.0 & 98.8 & 41.4 & 85.3 & 19.46 & 5.18 & 14.28 \\
  \agentconfig{d55e00}{GPT-6.2 Astra@Codex} & \textbf{75.0} &
  100.0 & 98.9 & 26.1 & 100.0 & 35.78 & 19.57 & 16.21 \\
  \agentconfig{0072b2}{GPT-6.2 Astra@Codex} & \textbf{74.7} &
  100.0 & 99.6 & 45.3 & 79.3 & 25.16 & 14.15 & 11.01 \\
  \agentconfig{d55e00}{Opus 5.5@Claude Code} & \textbf{72.1} &
  84.7 & 100.0 & 58.9 & 100.0 & 20.66 & 2.72 & 17.93 \\
  \agentconfig{0072b2}{DeepSeek V4.1 Flash@Pi-code} & \textbf{70.5} &
  100.0 & 99.2 & 30.4 & 81.8 & 8.00 & 0.38 & 7.61 \\
  \agentconfig{0072b2}{Opus 5.5@Claude Code} & \textbf{69.1} &
  86.8 & 100.0 & 40.3 & 98.4 & 20.64 & 9.41 & 11.23 \\
  \agentconfig{63676b}{Opus 5.5@Claude Code} & \textbf{68.7} &
  86.8 & 100.0 & 38.3 & 98.8 & 15.52 & 1.97 & 13.55 \\
  \agentconfig{d55e00}{DeepSeek V4.1 Flash@Pi-code} & \textbf{67.2} &
  85.0 & 100.0 & 57.7 & 84.6 & 5.79 & 0.35 & 5.44 \\
  \agentconfig{0072b2}{Sonnet 5.5@Claude Code} & \textbf{66.7} &
  84.5 & 99.0 & 41.1 & 95.6 & 18.52 & 2.38 & 16.13 \\
  \agentconfig{63676b}{Kimi K3.1 Pro@Pi-code} & \textbf{64.9} &
  100.0 & 91.8 & 15.7 & 87.3 & 84.01 & 7.90 & 76.12 \\
  \agentconfig{63676b}{Fable 5.2@Claude Code} & \textbf{63.8} &
  84.5 & 99.8 & 23.7 & 100.0 & 30.57 & 8.95 & 21.62 \\
  \agentconfig{63676b}{GPT-6.2 Sol@Codex} & \textbf{62.0} &
  90.5 & 74.7 & 36.7 & 88.9 & 17.91 & 4.81 & 13.10 \\
  \agentconfig{0072b2}{Kimi K3.1 Pro@Pi-code} & \textbf{61.9} &
  90.5 & 97.4 & 11.7 & 95.8 & 14.97 & 6.39 & 8.59 \\
  \agentconfig{63676b}{Sonnet 5.5@Claude Code} & \textbf{59.1} &
  86.8 & 99.1 & 25.3 & 79.6 & 6.44 & 1.57 & 4.87 \\
  \agentconfig{0072b2}{GLM-5.3@Pi-code} & \textbf{37.5} &
  50.0 & 99.5 & 36.6 & 84.9 & 18.08 & 4.35 & 13.72 \\
  \midrule
  \multicolumn{9}{@{}l}{\textbf{Mean by augmentation level}} \\
  \agentconfig{63676b}{Bare} & \textbf{70.7} &
  94.3 & 95.2 & 38.4 & 90.2 & 38.17 & 4.46 & 33.71 \\
  \agentconfig{0072b2}{Skills} & \textbf{67.7} &
  90.2 & 99.2 & 35.7 & 89.9 & 19.65 & 7.11 & 12.54 \\
  \agentconfig{d55e00}{Skills+Recipes} & \textbf{80.7} &
  96.6 & 99.8 & 59.0 & 92.6 & 27.38 & 7.15 & 20.23 \\
}